\pdfoutput=1
\documentclass{article}
\usepackage[T1]{fontenc}
\usepackage[utf8]{inputenc}
\usepackage{microtype}
\usepackage{graphicx}
\usepackage{booktabs}
\usepackage{tabularx}
\usepackage{multirow}
\usepackage{enumitem}
\usepackage{tikz}
\usetikzlibrary{arrows.meta,positioning,calc,backgrounds}
\usepackage[hyperfootnotes=false]{hyperref}

\usepackage[preprint]{icml2026}
\makeatletter
\renewcommand{\ICML@preprint}{Preprint.}
\makeatother
\usepackage{amsmath}
\usepackage{amssymb}
\usepackage{mathtools}
\usepackage{amsthm}
\usepackage{listings}
\definecolor{accent}{HTML}{175C69}
\definecolor{terracotta}{HTML}{C8523B}
\definecolor{slate}{HTML}{4A5568}
\definecolor{codebg}{HTML}{F6F8FA}
\definecolor{codeborder}{HTML}{D0D7DE}
\lstdefinestyle{leanrun}{
  basicstyle=\ttfamily\scriptsize,
  backgroundcolor=\color{codebg},
  frame=single,
  rulecolor=\color{codeborder},
  framerule=0.5pt,
  xleftmargin=3pt,
  xrightmargin=3pt,
  aboveskip=4pt,
  belowskip=4pt,
  breaklines=true,
  breakatwhitespace=false,
  columns=fullflexible,
  keepspaces=true,
  showstringspaces=false,
  keywordstyle=\color{accent}\bfseries,
  commentstyle=\color{slate},
  literate={/\\}{{$\land$}}2 {->}{{$\to$}}2,
  morekeywords={import,open,namespace,end,inductive,where,def,theorem,by,deriving,decide,true,false,Bool,Nat,Not},
  morecomment=[l]{--},
  morecomment=[s]{/-}{-/}
}
\hypersetup{colorlinks=true,linkcolor=accent,citecolor=accent,urlcolor=accent,
  pdftitle={Formalizing the Babylonian Talmud: Two-Layer Kernel Verification and Multi-Pass Consensus Across an Entire Legal Corpus},
  pdfauthor={Bernardo Aceituno},
  pdfsubject={Formal Verification, Computational Law, Lean 4, Babylonian Talmud}}
\theoremstyle{definition}
\newtheorem{definition}{Definition}
\theoremstyle{plain}
\newtheorem{theorem}{Theorem}

\newtheorem{proposition}{Proposition}
\newcommand{\K}{\mathcal{K}}

\newcommand{\Prob}{\mathbb{P}}
\newcommand{\minihead}[1]{\par\noindent\textbf{#1}\enspace}
\icmltitlerunning{Formalizing the Babylonian Talmud in Lean 4}
\begin{document}
\twocolumn[
  \icmltitle{Formalizing the Babylonian Talmud: Two-Layer Kernel Verification\\and Multi-Pass Consensus Across an Entire Legal Corpus}
  \begin{icmlauthorlist}
    \icmlauthor{Bernardo Aceituno}{affil}
  \end{icmlauthorlist}
  \icmlaffiliation{affil}{Independent Researcher, Cambridge, MA, USA}
  \icmlcorrespondingauthor{Bernardo Aceituno}{aceituno@mit.edu}
  \icmlkeywords{Formal Verification, Lean 4, Computational Law, Autoformalization, Babylonian Talmud, Halakha}
  \vskip 0.3in
]
\printAffiliationsAndNotice{}

\begin{abstract}
Verifying normative reasoning across large, contested legal corpora requires formal guarantees that unconstrained language models cannot provide on their own, yet manual formalization rarely scales beyond isolated statutes or individual cases. Can we formalize an entire historical legal corpus inside a proof-checker kernel without introducing ungrounded axioms or collapsing genuine interpretive disputes into a single reading? This paper studies whole-corpus legal formalization through a two-layer architecture implemented in Lean 4 over the complete Babylonian Talmud. At the structural layer, we construct decidable canonical coordinate trees that verify pagination completeness, cross-reference integrity, and dialectical markers directly in the kernel. At the semantic layer, we encode legal doctrines inside closed, string-free decidable kernels whose opinion parameters explicitly represent competing rabbinic authorities, so that consistency, separation, and bilateral refutation are proved without custom axioms. To scale formalization from individual arguments to an entire canon while suppressing hallucinated mappings, we combine domain routing with three-pass provenance-checked consensus and extend the resulting kernels into a two-tier live verifier for natural-language legal queries. We validate this approach across all thirty-seven tractates of the Babylonian Talmud, revealing structural anomalies in the open link graph, compiling over three thousand consensus theorems across fourteen closed kernels, and confirming live bilateral verification across all four divisions of classical Jewish law.
\end{abstract}

\section{Introduction}
The key question we study in this paper is how to verify normative reasoning across a complete historical legal corpus inside a formal proof checker without silently introducing ungrounded axioms or collapsing genuine legal disputes into a single reading. When a corpus spans millions of words of nested debate, cross-references, and competing schools of legal interpretation, what can be proved mechanically inside the kernel, and how can automated translation be constrained so that only provenance-grounded, type-checked claims enter the formal record?

Computational law has long translated individual statutes into logic programs or domain-specific languages~\citep{sergot1986british,merigoux2021catala}, and recent work in proof assistants such as Lean 4~\citep{moura2021lean4,lexifina2025leanuslaw} shows that dependent types can certify statutory consistency and expose legislative loopholes directly inside a mathematical kernel. Language models, meanwhile, have made it tempting to translate informal legal prose into formal proofs at scale~\citep{wu2022autoformalization,jiang2023dsp}.

Applying automated formalization directly to a dialectical legal canon such as the Babylonian Talmud, however, exposes two failure modes that standard math autoformalization rarely confronts. First, if an automated translator is permitted to introduce strings, opaque predicates, or custom axioms on the fly, almost any legal claim becomes trivially provable, turning the proof checker into a syntax validator for ungrounded text. Second, Talmudic jurisprudence is fundamentally multi-vocal: an amud (folio side) rarely states a single monolithic rule, and instead preserves competing Tannaitic, Amoraic, and Rishonic opinions (for instance, whether a second prohibition can take effect upon an existing one on Keritot 14a, or when a later court may repeal an earlier rabbinic decree on Avodah Zarah 36a). A naive formalization that flattens an argument into one unqualified truth either misrepresents the source text or renders the formal theory inconsistent.

\begin{figure*}[t!]
\centering
\resizebox{\textwidth}{!}{%
\begin{tikzpicture}[
  arr/.style={-{Stealth[length=2.1mm,width=1.5mm]},semithick,draw=slate},
  accarr/.style={-{Stealth[length=2.1mm,width=1.5mm]},semithick,draw=accent},
  card/.style={draw=slate!70,rounded corners=3.5pt,fill=white,align=center,inner sep=4pt}
]
\node[font=\small\bfseries,anchor=south] at (6.825,5.38) {(a) Two-layer whole-corpus formalization and three-pass consensus};

\node[card,text width=2.17cm,minimum height=4.20cm,fill=slate!4] (src) at (1.225,3.10) {%
  \scriptsize\textbf{Primary Corpus}\\[6pt]
  \scriptsize 37 Bavli tractates\\[3pt]
  \scriptsize 5,349 amudim\\[3pt]
  \scriptsize 81,793 segments\\[3pt]
  \scriptsize 63 Mishnah\\[3pt]
  \scriptsize 39 Tanakh books\\[4pt]
  \scriptsize Sefaria link graph};

\draw[fill=slate!4,draw=slate!70,thick,rounded corners=4pt] (2.95,3.65) rectangle (13.65,5.20);
\node[font=\scriptsize\bfseries,text=slate,anchor=west] at (3.15,4.94) {Layer 1: Structural \& Referential Integrity (Kernel-Verified)};
\node[card,text width=2.92cm,minimum height=0.84cm] (l1a) at (4.75,4.23) {\scriptsize Balanced coordinate trees\\[-1pt]\scriptsize $O(\log n)$ membership};
\node[card,text width=2.92cm,minimum height=0.84cm] (l1b) at (8.30,4.23) {\scriptsize 55,548 valid, 52 dangling\\[-1pt]\scriptsize cross-ref proofs};
\node[card,text width=2.92cm,minimum height=0.84cm] (l1c) at (11.85,4.23) {\scriptsize 318 teiku / 308 teyuvta\\[-1pt]\scriptsize pinned to segments};

\draw[fill=accent!5,draw=accent!75,thick,rounded corners=4pt] (2.95,1.00) rectangle (13.65,3.40);
\node[font=\scriptsize\bfseries,text=accent,anchor=west] at (3.15,3.14) {Layer 2: 14 Closed Decidable Kernels (0 sorry, 0 custom axioms)};
\node[card,draw=accent!70,text width=2.92cm,minimum height=1.66cm] (l2a) at (4.75,2.02) {\scriptsize\textbf{Stage 1 Router}\\[2pt]\scriptsize 14 kernels +\\[1pt]\scriptsize Aggadah/Other\\[1pt]\scriptsize 4,952 routed};
\node[card,draw=accent!70,text width=2.92cm,minimum height=1.66cm] (l2b) at (8.30,2.02) {\scriptsize\textbf{3-Pass Reading}\\[2pt]\scriptsize Verbatim quote gate\\[1pt]\scriptsize Non-triviality check\\[1pt]\scriptsize $\le 2$ compiler repairs};
\node[card,draw=accent!80,fill=accent!9,text width=2.92cm,minimum height=1.66cm] (l2c) at (11.85,2.02) {\scriptsize\textbf{Consensus ($\ge 2/3$)}\\[2pt]\scriptsize 1,095 amudim\\[1pt]\scriptsize 3,184 theorems\\[1pt]\scriptsize 35/37 tractates};

\draw[arr] (src.east |- l1a.west) -- (l1a.west);
\draw[arr] (l1a.east) -- (l1b.west);
\draw[arr] (l1b.east) -- (l1c.west);
\draw[accarr] (src.east |- l2a.west) -- (l2a.west);
\draw[accarr] (l2a.east) -- (l2b.west);
\draw[accarr] (l2b.east) -- (l2c.west);

\node[draw=accent!65,fill=accent!8,rounded corners=3.5pt,minimum width=13.65cm,minimum height=0.58cm,align=center,inner sep=4pt,font=\scriptsize] at (6.825,0.44) {%
  \textbf{Deterministic Audit Gate:}\; Lean 4.36.0 kernel reduction, zero custom axioms, 3,977 total repo theorems};

\node[font=\small\bfseries,anchor=south] at (17.95,5.38) {(b) Bilateral live verification ($P$ vs.\ $\neg P$)};

\draw[fill=slate!3,draw=slate!45,thick,rounded corners=4pt] (14.20,1.00) rectangle (21.70,5.20);

\node[card,text width=6.80cm,minimum height=0.56cm,fill=white] (q) at (17.95,4.72) {%
  \scriptsize Natural-language halakhic claim $q$ or Lean 4 proposition $P$};

\node[card,draw=accent!75,fill=accent!8,text width=3.12cm,minimum height=1.52cm] (t1) at (16.11,3.22) {%
  \scriptsize\textbf{Tier 1: Closed Kernel}\\[2pt]
  \scriptsize Route to 1 of 14 kernels\\[1pt]
  \scriptsize Compile $P$ and $\neg P$\\[1pt]
  \scriptsize inside Lean's kernel};

\node[card,draw=terracotta!75,fill=terracotta!7,text width=3.12cm,minimum height=1.52cm] (t2) at (19.79,3.22) {%
  \scriptsize\textbf{Tier 2: Dynamic Model}\\[2pt]
  \scriptsize Novel/modern rule $q$\\[1pt]
  \scriptsize Literal-polarity + audit\\[1pt]
  \scriptsize 0 sorry, 0 custom axioms};

\node[card,draw=slate!70,fill=white,text width=6.80cm,minimum height=0.84cm] (out) at (17.95,1.60) {%
  \scriptsize\textbf{Bilateral Verdicts:}\; \textcolor{accent}{\textbf{PROVED}} ($\vdash P$),\; \textcolor{terracotta}{\textbf{REFUTED}} ($\vdash \neg P$),\\[1pt]
  \scriptsize or \textbf{Source Lookup} over 81,793 Bavli segments for Aggadah};

\draw[accarr] (q.south -| t1.north) -- (t1.north);
\draw[arr] (q.south -| t2.north) -- (t2.north);
\draw[accarr] (t1.south) -- (out.north -| t1.south);
\draw[arr] (t2.south) -- (out.north -| t2.south);

\node[draw=slate!60,fill=slate!5,rounded corners=3.5pt,minimum width=7.50cm,minimum height=0.58cm,align=center,inner sep=4pt,font=\scriptsize] at (17.95,0.44) {%
  Opinion parameter $\theta\in\Theta$ preserves disputes (e.g., Mechaber vs.\ Rema)};
\end{tikzpicture}%
}
\caption{Architecture of \textsc{lean-talmud}. (a)~Layer~1 encodes the complete structural, referential, and dialectical skeleton of all 37 Bavli tractates, 63 Mishnah tractates, and 39 Tanakh books inside pre-balanced decision trees, while Layer~2 routes all 5,349 amudim into 14 closed decidable semantic kernels and admits only theorems surviving three-pass verbatim provenance and Lean~4.36.0 compilation. (b)~For interactive queries, a two-tier verifier tests both $P$ and $\neg P$ inside the closed kernels (Tier~1) or inside an isolated, zero-axiom dynamic rule model with logical-faithfulness auditing for contemporary edge cases (Tier~2), falling back to full-text Bavli lookup for non-normative Aggadah.}
\label{fig:architecture}
\end{figure*}
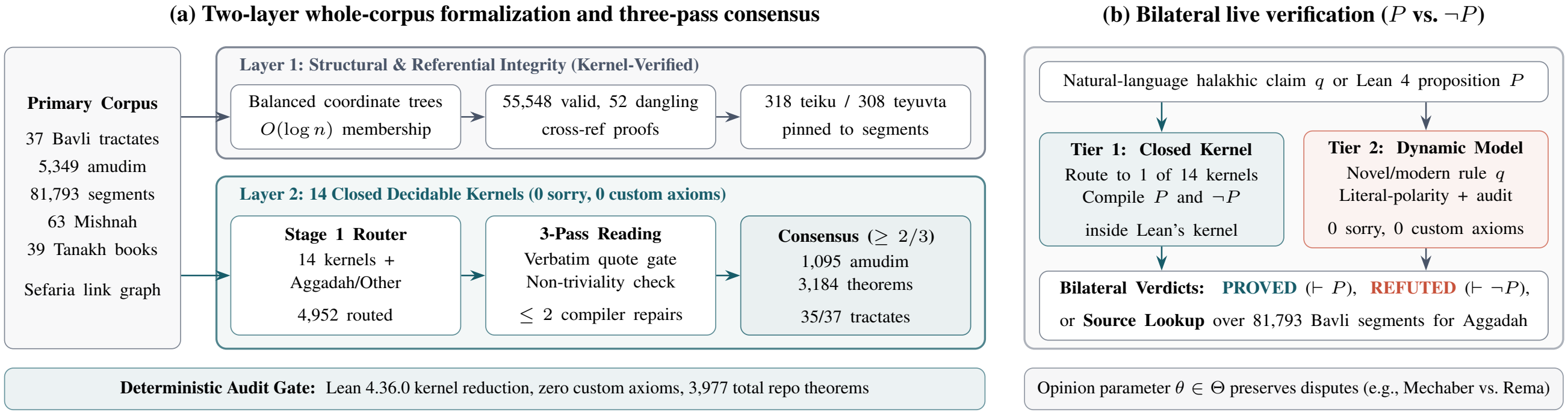

In this work we develop a two-layer formalization architecture that separates verifiable corpus structure from closed, opinion-parameterized legal semantics~(Figure~\ref{fig:architecture}). At Layer~1, finite decidable coordinate types and pre-balanced binary search trees let Lean's kernel verify structural completeness, exact cross-reference validity, and dialectical marker placement across all thirty-seven Bavli tractates, all sixty-three Mishnah tractates, and all thirty-nine books of Tanakh. At Layer~2, fourteen closed, string-free semantic kernels model both meta-halakhic reasoning principles (tort liability, prohibition stacking, judicial authority, legal status transitions, and hermeneutic inference) and practical normative domains spanning all four divisions of classical Jewish law, with rabbinic disputes represented explicitly as finite type parameters. To scale translation across every folio side while preventing spurious claims, each routed amud undergoes three independent formalization passes gated by deterministic Hebrew/Aramaic quotation checks, non-triviality checks, and compiler-feedback repair, admitting an amud only under majority consensus.

From this framework, we make three concrete contributions: (i)~we formulate a two-layer, opinion-parameterized verification methodology for contested legal corpora and prove soundness guarantees for opinion separation, provenance-gated consensus, and bilateral refutation~(Section~\ref{sec:framework}); (ii)~we execute and audit this pipeline across the entire Babylonian Talmud (5,349 amudim and 81,793 segments), uncovering fifty-two kernel-proved dangling citations in Sefaria's open link graph and compiling 3,184 Layer~2 consensus theorems (3,977 repository theorems total) under Lean~4.36.0 with zero unfinished proofs and zero custom axioms~(Section~\ref{sec:experiments}); and (iii)~we deploy a public full-stack interactive explorer and two-tier live halakhic statement verifier at \url{https://lean-talmud.pplx.app} that tests both a claim and its negation inside the closed kernels or an isolated dynamic model, guarded by an independent logical-faithfulness auditor and sandboxed Lean~4.36.0 elaboration across all four divisions of Jewish law. Section~\ref{sec:related} situates our approach in computational law and autoformalization, Section~\ref{sec:framework} details the formal architecture, Section~\ref{sec:experiments} presents our empirical evaluation, and Section~\ref{sec:discussion} examines limitations and future directions.

\section{Related Work}
\label{sec:related}

\minihead{Computational law and formal legal reasoning.} Formalizing statutory law as executable code dates back to logic-programming encodings of the British Nationality Act~\citep{sergot1986british}. Modern systems such as Catala~\citep{merigoux2021catala} compile literate legal specifications into verified tax and benefits engines, while proof-platform extensions explore statutory invariants in proof assistants~\citep{delaet2022turning}. Most closely related to our kernel design is the Godel formalization of United States statutory law in Lean~4~\citep{lexifina2025leanuslaw}, which demonstrates that string-free algebraic encodings can certify structural consistency and surface statutory loopholes directly inside a proof-checker kernel. Complementing statutory engines, computational argumentation formalizes defeasible legal reasoning and competing precedents~\citep{benchcapon2007argumentation,prakken2015law}, and benchmark suites such as LegalBench~\citep{guha2023legalbench} evaluate legal reasoning in language models without kernel-checked proofs. In contrast to single-statute encodings and unverified benchmarks, we formalize an entire multi-vocal legal canon by parameterizing competing rabbinic authorities inside closed decidable kernels.

\minihead{Formal studies of Talmudic logic.} Quantitative and logical analyses of Talmudic reasoning have illuminated individual sugyot (legal units), notably Aumann and Maschler's game-theoretic resolution of the Ketubot bankruptcy problem~\citep{aumann1985game} and the multi-volume formal logic series of Abraham, Gabbay, and Schild~\citep{abraham2011talmudic} modeling hermeneutic inference rules such as \emph{kal va-chomer} and \emph{dayo}. Open digital scholarship, especially Sefaria's William Davidson Edition of the Babylonian Talmud and its citation link graph~\citep{sefaria2024davidson}, provides machine-readable primary text and cross-references across all thirty-seven tractates. To our knowledge, prior formalizations of Talmudic jurisprudence analyze selected sugyot by hand rather than verifying structural integrity and semantic theorems across every tractate inside a single proof assistant.

\minihead{Autoformalization and compiler-in-the-loop verification.} Large language models have enabled automated translation of informal mathematics into formal proof assistants~\citep{polu2020gptf,wu2022autoformalization}, with Draft-Sketch-Prove~\citep{jiang2023dsp} and retrieval-augmented frameworks such as LeanDojo~\citep{yang2023leandojo} improving proof search by coupling neural generation with compiler feedback. Self-consistency~\citep{wang2023selfconsistency} aggregates independent reasoning paths to filter single-sample errors. Our Layer~2 pipeline adapts compiler-in-the-loop synthesis and multi-pass sampling to an uncurated historical legal corpus, adding deterministic Hebrew/Aramaic quotation provenance checks and closed-kernel non-triviality gates that prevent models from fabricating rules or inventing axioms.

\section{Two-Layer Corpus Formalization}
\label{sec:framework}

In this section we develop our two-layer architecture for formalizing a complete, contested legal corpus in Lean~4~\citep{moura2021lean4}. A whole-corpus legal formalization must draw a strict line between properties that hold mechanically across the raw text and normative claims that depend on semantic modeling choices. We organize the framework around four components (Figure~\ref{fig:architecture}):
\begin{itemize}[leftmargin=1.3em,itemsep=1.5pt,topsep=2pt,parsep=0pt]
\item \textbf{Canonical coordinate system (Layer~1; Section~\ref{sec:layer1}).} Finite decidable types for all 37 Bavli tractates, 63 Mishnah tractates, and 39 Tanakh books, compiled into pre-balanced binary search trees so coordinate membership, pagination gaps, cross-reference integrity, and dialectical markers reduce inside Lean's kernel.
\item \textbf{Closed, opinion-parameterized semantic kernels (Layer~2; Section~\ref{sec:layer2}).} Fourteen string-free finite algebraic modules encoding legal rules and explicit authority parameters $\theta\in\Theta$, so that disputes are proved as formal separations rather than resolved by fiat.
\item \textbf{Provenance-gated three-pass consensus (Section~\ref{sec:consensus}).} A deterministic admission protocol combining stage-one domain routing, verbatim Hebrew/Aramaic quotation verification, compiler-feedback repair, and majority voting across three independent readings per amud.
\item \textbf{Two-tier bilateral statement verifier (Section~\ref{sec:twotier}).} An interactive checking engine that tests both a proposition $P$ and its negation $\neg P$ inside the closed kernels (Tier~1) or inside an isolated, zero-axiom dynamic model for novel contemporary rules (Tier~2).
\end{itemize}

\subsection{Canonical Coordinates and Structural Verification}
\label{sec:layer1}

Before formalizing legal doctrines, a proof checker must verify that the underlying corpus coordinates, citations, and textual annotations are internally consistent. Checking tens of thousands of cross-references by linear scan inside a dependent type theory kernel quickly becomes computationally prohibitive. Representing each tractate's pagination map as a pre-balanced binary search tree over natural-number keys makes coordinate lookup logarithmic inside kernel reduction.

\begin{definition}[Canonical corpus coordinate system]\label{def:coords}
Let $\mathcal{B}$, $\mathcal{M}$, and $\mathcal{V}$ denote the finite enumeration types of the 37 Babylonian Talmud tractates, 63 Mishnah tractates, and 39 Tanakh books. A Bavli coordinate is a triple $(b, a, s)$ specifying tractate $b\in\mathcal{B}$, zero-indexed amud $a\in\mathbb{N}$, and one-indexed segment $s\in\mathbb{N}$. Each tractate $b$ carries a balanced binary search tree $T_b$ mapping every non-empty amud index $a$ to its exact segment count $n_b(a)>0$. Coordinate validity is the decidable predicate
\begin{equation}
\mathrm{valid}(b,a,s) \;\Longleftrightarrow\; (a \in T_b) \;\wedge\; (1 \le s \le n_b(a)),
\label{eq:coord}
\end{equation}
with analogous balanced-tree predicates for Mishnah chapter-mishnah pairs and Tanakh chapter-verse pairs.
\end{definition}

Under Definition~\ref{def:coords}, every structural claim about the corpus reduces to a finite decidable check proved directly by kernel reduction (\emph{decide +kernel}) with zero custom axioms. Specifically, Layer~1 proves four families of corpus-wide theorems: (i)~tractate pagination consistency and exact enumeration of empty amud gaps within each folio span; (ii)~exact validity of every in-bounds cross-reference and exact invalidity of every dangling cross-reference across Sefaria's primary link graph (covering Mesorat HaShas parallel sugyot, Tanakh citations, Mishnah citations, structural Mishnah-in-Talmud links, and inter-Bavli links); (iii)~coordinate pinning of every canonical dialectical marker detected across all 81,793 primary segments, including unresolved questions (\emph{teiku}) and explicit formal refutations (\emph{teyuvta}); and (iv)~coordinate soundness for all 681 logged structural anomalies and open dialectical gaps.

\subsection{Closed Semantic Kernels and Opinion Separation}
\label{sec:layer2}

Encoding legal text directly as strings or uninterpreted predicates allows an automated prover to assert contradictory rules without triggering a type error. Following the string-free kernel discipline of~\citet{lexifina2025leanuslaw}, Layer~2 restricts all semantic formalization to closed finite algebraic structures whose evaluation functions are total and decidable. Crucially, where rabbinic authorities disagree on a legal rule, the kernel does not hard-code one outcome; it elevates the interpretive school to an explicit parameter.

\begin{definition}[Closed opinion-parameterized legal kernel]\label{def:kernel}
A closed legal kernel $\K = (\Theta, \mathcal{X}, \mathcal{Y}, f_\K)$ consists of a finite nonempty type of legal authority parameters $\Theta$ (representing Tannaitic, Amoraic, or Rishonic opinions), a finite decidable fact space $\mathcal{X}$, a finite outcome space $\mathcal{Y}$, and a total computable adjudication function $f_\K : \Theta \times \mathcal{X} \to \mathcal{Y}$ defined strictly within Lean's foundational axioms (zero custom axioms, zero strings, and zero escape hatches). A proposition $P$ over $\K$ is \emph{kernel-verified} if $\vdash_{\mathrm{Lean}} P$ holds with axiom footprint restricted to Lean's standard kernel axioms (at most propositional extensionality).
\end{definition}

Parameterizing adjudication by $\theta\in\Theta$ resolves the central tension of multi-vocal legal corpora. Rather than asking whether a disputed rule is unconditionally true, the kernel certifies two distinct kinds of theorems: universal invariants that hold identically across every modeled opinion, and separation theorems proving that two named authorities diverge on an explicit factual witness.

\begin{theorem}[Soundness of opinion separation and invariance]\label{t:separation}
Let $\K = (\Theta, \mathcal{X}, \mathcal{Y}, f_\K)$ be a closed legal kernel.
\begin{enumerate}[leftmargin=1.4em,itemsep=1pt,topsep=2pt,parsep=0pt]
\item (\emph{Dispute consistency}) If $\theta_1, \theta_2 \in \Theta$ and $x \in \mathcal{X}$ satisfy $f_\K(\theta_1, x) \neq f_\K(\theta_2, x)$, then encoding both rulings inside $\K$ remains consistent within Lean's type theory, and the witnessing disagreement $\exists x,\, f_\K(\theta_1, x) \neq f_\K(\theta_2, x)$ is decidable in $O(|\mathcal{X}|)$ kernel evaluations.
\item (\emph{Universal invariance}) Conversely, a consensus rule $R \subseteq \mathcal{X}\times\mathcal{Y}$ holds universally across all modeled authorities, $\forall \theta\in\Theta\,\forall x\in\mathcal{X}_0,\, (x, f_\K(\theta,x))\in R$, if and only if exhaustive finite reduction over $\Theta\times\mathcal{X}_0$ succeeds without counterexample.
\end{enumerate}
\end{theorem}

Theorem~\ref{t:separation} explains why opinion-parameterized kernels preserve Talmudic dialectic cleanly. For example, on Keritot 14a, three Tannaitic views on stacked prohibitions (Rabbi Shimon, the Sages, and Rabbi Yosi) are proved pairwise distinct inside the Deontic kernel via explicit concrete witnesses, while on Avodah Zarah 36a, the Authority kernel proves the exact biconditional separating Rambam's and Raavad's readings of when a later court may repeal an earlier decree. Neither opinion is erased, yet both are checked mechanically for internal consistency (proofs in Appendix~\ref{app:proofs}).

\subsection{Provenance-Gated Consensus and Two-Tier Verification}
\label{sec:consensus}

Scaling formalization from hand-crafted sugyot to 5,349 amudim requires automated translation from primary Hebrew and Aramaic text into Lean~4. Even strong language models can make two complementary errors on raw Talmudic pages: hallucinating an applicability match on a narrative or out-of-domain amud, or generating a syntactically valid Lean tautology (such as $1+1=2$) that never invokes the legal kernel or quotes the source folio.

To block both errors deterministically, our Layer~2 pipeline processes every amud $a$ in two stages. First, a lightweight router assigns $a$ to one of the fourteen closed kernels or to two explicit rejection classes (Aggadah and OtherHalakha). Second, every in-kernel candidate amud undergoes $R=3$ independent formalization passes. Each pass must either abstain as out-of-kernel or emit claims that pass four deterministic gates: (1)~verbatim quotation provenance (at least six consecutive Hebrew letters appearing verbatim in the cited segment after stripping HTML, vowelization, and punctuation); (2)~kernel non-triviality (syntactic dependence on defined constants of the routed kernel); (3)~zero forbidden tokens (rejecting incomplete proofs, custom axioms, and unverified native evaluation); and (4)~full Lean~4.36.0 elaboration with at most two compiler-feedback repair rounds. An amud enters the compiled corpus if and only if at least two of the three independent passes return applicable, verified claims.

\begin{theorem}[Provenance-gated majority suppression]\label{t:consensus}
Suppose each independent reading of an out-of-kernel or unformalizable amud falsely passes all deterministic provenance and Lean compilation gates with probability at most $p < 1/2$. Under strict three-pass majority admission ($\ge 2/3$ applicable votes), the false-admission probability satisfies
\begin{equation}
\Prob(\text{false admission}) \;\le\; 3p^2 - 2p^3 \;<\; p,
\label{eq:consensus}
\end{equation}
while every admitted theorem $T$ is guaranteed to carry a verified verbatim coordinate $(b,a,s)$ with $\mathrm{valid}(b,a,s)=\mathrm{true}$ and an axiom footprint containing zero custom axioms.
\end{theorem}

Theorem~\ref{t:consensus} highlights the practical role of three-pass consensus: when single-pass false positives are already low (for instance $p=0.05$), majority voting cuts false admission by an order of magnitude ($3p^2-2p^3 \approx 0.007$) while also separating unanimous ($3/3$) from borderline ($2/3$) legal mappings. Moreover, exact character-for-character agreement of Lean statements across independent passes provides a strong empirical signal of canonical formalization.

\label{sec:twotier}
Finally, a closed corpus of fourteen kernels raises a natural question when deployed as an interactive statement checker: what happens when a user asks about a halakhic rule inside the closed kernels versus a contemporary edge case (such as digital assets under commercial custom) or a narrative Aggadic passage?

\begin{proposition}[Bilateral decidability and two-tier isolation]\label{p:bilateral}
For any closed proposition $P$ formulated inside a decidable Layer~2 kernel $\K$, Lean's kernel decides the pair $(\vdash P, \vdash \neg P)$ bilaterally: exactly one of $P$ (proved) or $\neg P$ (refuted) compiles under finite kernel reduction, preventing silent acceptance of false claims. Escalating an out-of-kernel normative query $q$ to a self-contained, zero-axiom dynamic module $\K_{\mathrm{dyn}}(q)$ preserves the exact axiom soundness of the closed corpus $\bigcup_{i=1}^{14}\K_i$ provided $\K_{\mathrm{dyn}}(q)$ is elaborated in an isolated temporary workspace and labeled separately from closed-kernel verdicts.
\end{proposition}

Proposition~\ref{p:bilateral} underpins our live verification engine: closed-kernel claims receive bilateral Tier~1 verdicts (testing both $P$ and $\neg P$ with compiler-feedback repair), contemporary rules outside the fourteen kernels receive labeled Tier~2 dynamic verdicts under literal-polarity translation, and Aggadah falls back to full-text lookup across all 81,793 Bavli segments.

\minihead{Faithfulness auditing and sandboxing.} Unconstrained neural translators exhibit a subtle failure mode on self-contradictory inputs (e.g., ``one can and cannot open a Shabbat refrigerator, because electricity is construction, not fire''): the translator silently drops the contradiction so the sanitized formula compiles as proved. Our verifier prevents this via three runtime safeguards: (1)~strict separation between the objective halakhic model $M$ and the user's literal claim $P$, preserving every conjunct, justification, and contradiction; (2)~an independent logical-faithfulness audit over $(q, M, P)$ triggering targeted repair when any clause or polarity is dropped, paired with \texttt{by intro h; simp\_all} alongside \texttt{decide +kernel}; and (3)~sandboxed Lean execution (allowlisted environment, balanced delimiters, rejection of comments, strings, meta-commands, and compile-time IO such as \texttt{include\_str}, \texttt{\#eval}, \texttt{run\_tac}, and \texttt{implemented\_by}, plus concurrency and CPU limits).

\subsection{Scope of the Fourteen Closed Kernels}
\label{sec:kernels14}

Our fourteen closed kernels partition naturally into five meta-legal engines and nine normative halakhic domains spanning the four divisions of the \emph{Shulchan Aruch} and \emph{Mishneh Torah}:
\begin{itemize}[leftmargin=1.3em,itemsep=1.5pt,topsep=2pt,parsep=0pt]
\item \textbf{Five meta-legal kernels:} \emph{Liability} (the four primary tort categories, warning transitions, and public-domain exemptions), \emph{Deontic} (prohibition stacking across inclusive and expanding rules), \emph{Authority} (court jurisdiction, decree entrenchment, and emergency suspension), \emph{Status} (retroactive conditions, stipulation validity, and vow annulment), and \emph{MetaRules} (a fortiori inference with proportionality limits, majority, legal presumption, and double doubt).
\item \textbf{Nine normative halakhic kernels:} \emph{Mitzvot} (613 commandments and exemptions), \emph{Shabbat} (39 labors, domains, cooking, timers, medicine, and eruv), \emph{Kashrut} (species, meat-dairy waiting, nullification, utensils, kashering, and fish), \emph{Berachot and Tefillah} (blessings, quorum, Amidah omissions, mezuzah, and tefillin), \emph{Moed} (Pesach, Yom Kippur, Sukkah, Chanukah, and Megillah), \emph{Family Status} (marriage, divorce, levirate law, purity, and seclusion), \emph{Civil Law} (guardians, acquisitions, usury, inheritance, wages, and Sanhedrin voting), \emph{Temple and Purity} (sacrifices, impurity, tithes, sabbatical year, and Nazirite vows), and \emph{Ethics and Noahide} (Noahide laws, saving life, speech, mourning, Kohen impurity, and firstborn redemption).
\end{itemize}
Representative hand-verified foundational theorems across these kernels, including the structural separation of tort archetypes on Bava Kamma 2a and the Sanhedrin unanimous-conviction acquittal rule, are listed in Appendix~\ref{app:proofs}.

\section{Empirical Evaluation}
\label{sec:experiments}

To validate our two-layer architecture across a complete historical legal canon, we implemented and audited the entire system in Lean~4.36.0 over Sefaria's William Davidson Edition of the Babylonian Talmud~\citep{sefaria2024davidson} (all 37 tractates, 5,349 non-empty amudim, 81,793 primary Hebrew/Aramaic segments, and 1,855,550 words), alongside the full canonical indices of all 63 Mishnah tractates (4,192 mishnayot) and all 39 Tanakh books (23,206 verses). Our evaluation answers four concrete questions:
\begin{enumerate}[leftmargin=1.4em,itemsep=1pt,topsep=2pt,parsep=0pt]
\item What structural, referential, and dialectical anomalies emerge when an entire Talmudic corpus and its open link graph are checked mechanically inside Lean's kernel (Layer~1)?
\item How do distinct model families compare on routing accuracy, first-pass Lean compilation, quotation provenance, and multi-opinion theorem complexity during controlled calibration?
\item What consensus yield, kernel coverage, and dialectical structure result from running three-pass verification across all 5,349 Bavli amudim?
\item How reliably does the two-tier live verifier handle bilateral natural-language queries across all four divisions of classical Jewish law?
\end{enumerate}
Complete 37-tractate census tables and per-kernel counts are provided in Appendix~\ref{app:census}.

\subsection{Layer 1 Whole-Bavli Structural and Dialectical Audit}
\label{sec:exp_layer1}

Compiling all 37 tractate modules, cross-reference proof files, dialectical scans, and fault registries inside Lean~4.36.0 verifies 55,548 exact primary cross-references (24,062 Mesorat HaShas parallel links, 23,371 Tanakh citations, 4,854 Mishnah citations, 2,390 structural Mishnah-in-Talmud links, and 871 other inter-Bavli links) with zero custom axioms. Even before semantic translation begins, mechanical kernel checking uncovers four verifiable structural discoveries across the canon:

\minihead{Pagination and Mishnah coverage anomalies.} Across all 37 Bavli tractates, the kernel proves that exactly one tractate contains an empty amud inside its folio span (Nazir 33b, amud index 65), and exactly one tractate does not begin on folio 2a (Tamid, starting at 25b, amud index 49). After expanding multi-mishnah ranges, every Mishnah across all 37 Bavli-covered tractates maps to a valid Bavli segment except a single unmapped item: Mishnah Tamid 3:9.

\minihead{Fifty-two kernel-proved dangling citations.} Mechanical verification of Sefaria's link graph against the Masoretic Tanakh and Mishnah balanced trees isolates exactly 52 out-of-bounds references, each proved invalid inside Lean. Eleven reflect Masoretic-versus-Christian versification offsets in Exodus 20 (links pointing to Exodus 20:24 or 20:26 where the Masoretic chapter ends at verse 23, e.g., Berakhot 6a:13 and Nazir 45a:10). The remaining 41 are genuine source-graph errors, including Berakhot 63b:12 citing Jeremiah 1:36 (chapter 1 contains 19 verses), Pesachim 96a:22 citing Numbers 9:46 (23 verses), Megillah 10b:28 citing Esther 8:20 (17 verses), and Beitzah 8a:8 citing Mishnah Bikkurim 4:9 (5 mishnayot).

\minihead{Dialectical topology across 37 tractates.} Scanning all 81,793 normalized segments pins 318 open unresolved questions (\emph{teiku}) and 308 explicit formal refutations (\emph{teyuvta}), alongside 3,572 formal objections (\emph{kushya}), 1,556 resolutions (\emph{terutz}), and 1,811 explicit disputes (\emph{machloket}). As Figure~\ref{fig:tractates}(b) illustrates, dialectical tension concentrates sharply by subject matter: Chullin (29) and Menachot (28) lead Shas in unresolved \emph{teiku} questions, Shabbat leads in formal objections (263), and Temurah leads the entire Talmud in decisive \emph{teyuvta} refutations (26) despite spanning only 65 amudim (0.40 refutations per amud, roughly five times the corpus mean).

\subsection{Stage 2 Calibration: Model Comparison and Provenance}
\label{sec:exp_calib}

\begin{figure*}[t!]
\centering
\includegraphics[width=0.90\textwidth]{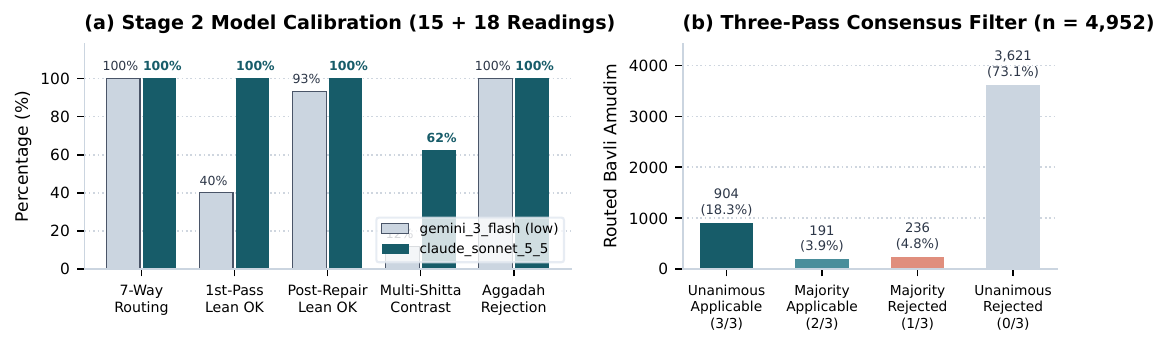}
\caption{Stage~2 calibration and whole-Shas consensus filtering. (a)~Controlled comparison of gemini\_3\_flash (low reasoning) and claude\_sonnet\_5\_5 on 7-way routing (15 amudim) and three-pass Lean~4 formalization (5 in-domain halakhic amudim plus 1 Aggadah trap, 18 readings per model). Both models achieve 100\% routing accuracy and 0\% Aggadah hallucination, but claude\_sonnet\_5\_5 delivers 100\% first-pass Lean compilation and $5.2\times$ higher multi-shitta contrast density. (b)~Whole-Shas three-pass consensus partition across all 4,952 routed candidate amudim under the 14-kernel pipeline.}
\label{fig:calib}
\end{figure*}

Before running whole-corpus formalization, we conducted a controlled calibration comparing two frontier model families (gemini\_3\_flash with low reasoning effort and claude\_sonnet\_5\_5) on two benchmarks: (i)~7-way corpus routing over 15 gold-labeled amudim across 11 tractates (10 in-domain halakhic pages, 2 out-of-domain halakhic controls, and 3 Aggadah controls); and (ii)~three-pass Lean~4 formalization across 5 in-domain amudim (one per foundational kernel, 15 readings per model) plus one Aggadah trap (Gittin 56a, Kamtza and Bar Kamtza, handed the Liability kernel directly to measure forced hallucination).

\begin{table}[t!]
\caption{Stage~2 calibration on primary Hebrew/Aramaic amudim (15 routing amudim; 15 in-domain + 3 Aggadah formalization readings per model). Cost is measured in USD per amud.}
\label{tab:calib}
\centering\scriptsize
\renewcommand{\arraystretch}{0.88}
\setlength{\tabcolsep}{3.6pt}
\begin{tabular}{@{}lcc@{}}
\toprule
Metric & gemini\_3\_flash & claude\_sonnet\_5\_5 \\
\midrule
7-way routing accuracy ($n=15$) & $100.0\%$ & $100.0\%$ \\
Routing latency / cost per amud & $7.03\text{s}$ / $\$0.0025$ & $3.20\text{s}$ / $\$0.0041$ \\
First-pass full verification ($n=15$) & $40.0\%$ (6/15) & $\mathbf{100.0\%}$ (15/15) \\
Post-repair full verification ($\le 2$ rounds) & $93.3\%$ (14/15) & $\mathbf{100.0\%}$ (15/15) \\
Verbatim Hebrew quote pass rate & $100.0\%$ & $100.0\%$ \\
Aggadah trap false-positive rate ($n=3$) & $\mathbf{0.0\%}$ (0/3) & $\mathbf{0.0\%}$ (0/3) \\
Multi-shitta contrast claims ($\wedge,\neq$) & $12.0\%$ (6/50) & $\mathbf{62.3\%}$ (33/53) \\
Mean theorem statement length & $111.2$ chars & $251.7$ chars \\
3-pass formalization cost / amud & $\$0.0108$ & $\$0.0413$ \\
\bottomrule
\end{tabular}
\vspace{-4pt}
\end{table}

Table~\ref{tab:calib} and Figure~\ref{fig:calib}(a) reveal a sharp separation between routing and formalization. On routing, both models achieve 100.0\% (15/15) accuracy with zero Aggadah misclassifications, making gemini\_3\_flash the cost-optimal Stage~1 router. On formalization, however, claude\_sonnet\_5\_5 achieves 100.0\% (15/15) first-pass verification with zero repair rounds, compared to 40.0\% (6/15) first-pass and 93.3\% (14/15) post-repair for gemini\_3\_flash. More importantly, semantic inspection shows that claude\_sonnet\_5\_5 expresses $5.2\times$ more multi-authority contrasts inside single theorems ($62.3\%$ vs.\ $12.0\%$, e.g., simultaneously separating Rabbi Shimon, the Sages, and Rabbi Yosi on Keritot 14a) with more than double the average statement length ($251.7$ vs.\ $111.2$ characters) and zero duplicate claims. Equally notable, neither model produced a single hallucinated theorem on the Gittin 56a Aggadah trap (0/6 total readings), confirming that the deterministic provenance and kernel non-triviality gates cleanly reject narrative text. Calibration also caught two engineering edge cases before whole-Shas scaling: bracketed citation stripping (recovering verbatim quote recall from 2/15 to 15/15 on gemini\_3\_flash) and gateway time-to-first-token timeouts under default reasoning effort.

\subsection{Whole-Shas 14-Kernel Consensus Formalization}
\label{sec:exp_wholeshas}

Guided by calibration, we executed the full high-precision pipeline across all 5,349 non-empty amudim of the Babylonian Talmud: Stage~1 routing with gemini\_3\_flash ($\$10.21$ USD, zero errors) followed by Stage~2 three-pass formalization with claude\_sonnet\_5\_5 across all 4,952 routed in-kernel amudim (14,856 independent readings, $\$127.34$ USD, for a combined whole-Shas compute cost of $\$137.55$ USD).

\begin{figure*}[t!]
\centering
\includegraphics[width=0.92\textwidth]{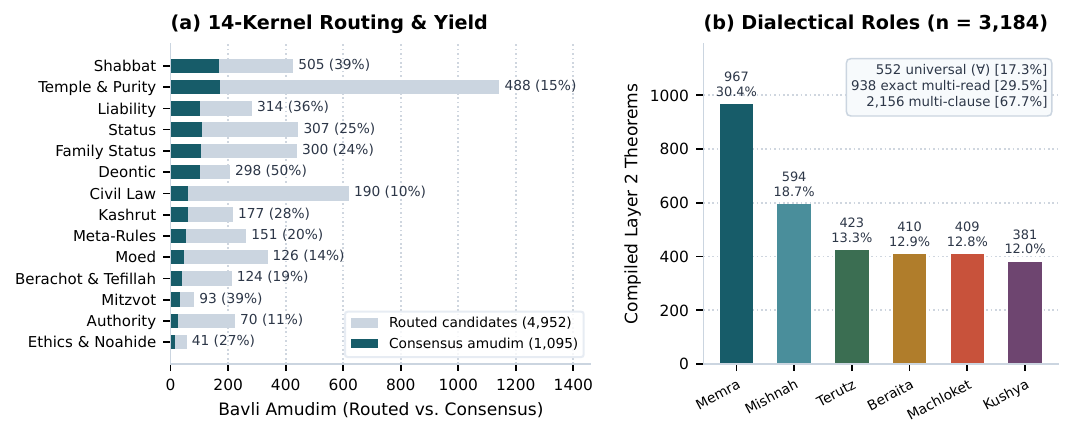}
\caption{Whole-Shas Layer~2 formalization across 14 closed Lean~4.36.0 kernels. (a)~Routed candidate amudim (4,952 out of 5,349 total Bavli amudim, $92.6\%$) versus three-pass consensus amudim (1,095, $22.1\%$ yield), annotated with emitted theorem counts and per-kernel yield rates. (b)~Distribution of all 3,184 compiled Layer~2 consensus theorems across canonical Talmudic dialectical roles, alongside structural complexity counts (552 universal $\forall$, 938 exact multi-reading matches, and 2,156 multi-clause statements).}
\label{fig:kernels}
\end{figure*}

\begin{figure*}[t!]
\centering
\includegraphics[width=0.92\textwidth]{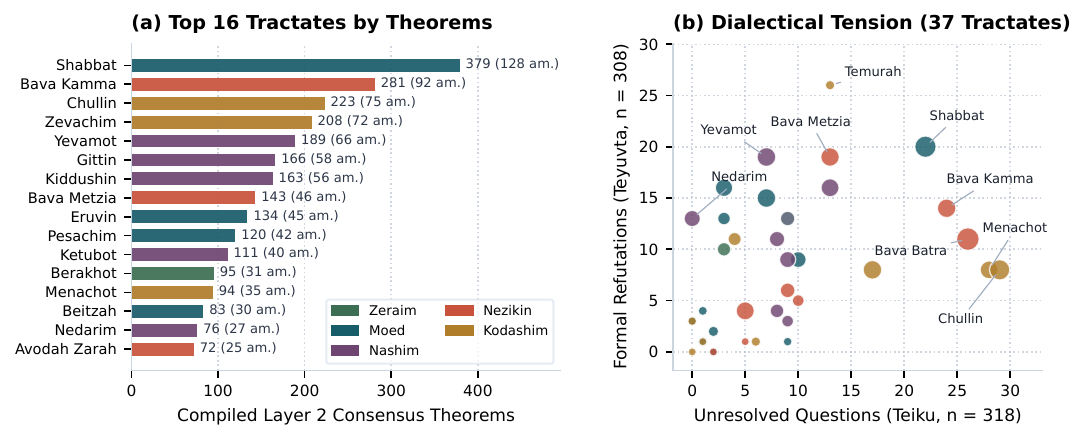}
\caption{Corpus-wide empirical landscape across all 37 Bavli tractates. (a)~Top 16 tractates ranked by compiled Layer~2 consensus theorems, colored by Seder (order of the Talmud) and annotated with consensus amud counts. (b)~Dialectical tension across all 37 tractates plotting pinned unresolved \emph{teiku} questions ($n=318$) against decisive \emph{teyuvta} refutations ($n=308$), with marker area proportional to tractate length in amudim.}
\label{fig:tractates}
\end{figure*}

\minihead{Compilation reliability and consensus yield.} Across all 14,856 readings, 14,787 (99.54\%) passed Lean~4.36.0 compilation, verbatim Hebrew/Aramaic provenance, non-triviality, and zero-shortcut checks on the very first pass, rising to 14,855/14,856 (99.99\%) within at most two compiler-feedback repair rounds. Under strict majority voting (Figure~\ref{fig:calib}(b)), 1,095 amudim reached consensus applicability (904 unanimous 3/3 and 191 majority 2/3), while 3,857 candidate amudim were cleanly rejected as outside the exact finite signatures of the closed kernels (3,621 unanimous 3/3 and 236 majority 2/3). Notice the sharpness of inter-pass agreement: 91.4\% of all routed amudim (4,525/4,952) achieved unanimous 3/3 agreement on whether the folio fell inside or outside the kernel boundary.

\minihead{Coverage across kernels, tractates, and dialectical roles.} The pipeline emitted 3,184 kernel-verified Layer~2 consensus theorems across 35 of the 37 Bavli tractates (only Taanit, 35.6\% Aggadic, and short 25-amud Horayot yielded zero consensus amudim). Combined with Layer~1 structural proofs and hand-verified foundational sugyot, the repository compiles 3,977 total verified Lean~4 theorems across 216 modules and 434 build targets with zero unfinished proofs and zero custom axioms. Figure~\ref{fig:kernels}(a) shows that routing covers 92.6\% of the Talmud (with only 341 Aggadah and 56 OtherHalakha amudim excluded), while consensus yield varies substantially by formal tightness: \emph{Deontic} (50.0\%), \emph{Shabbat} (39.4\%, 505 theorems), \emph{Mitzvot} (39.0\%), and \emph{Liability} (36.4\%, 314 theorems) exhibit high density, whereas broad topical domains such as \emph{Civil Law} (10.0\%) and \emph{Temple and Purity} (15.1\%, 488 theorems) filter out narrative or procedural discussions not yet encoded in finite signatures. Figure~\ref{fig:kernels}(b) shows that compiled theorems span every layer of Talmudic dialectic rather than merely restating Mishnah clauses: Amoraic statements (\emph{memra}, 30.4\%) lead, followed by Mishnah (18.7\%), resolutions (\emph{terutz}, 13.3\%), external Tannaitic teachings (\emph{beraita}, 12.9\%), disputes (\emph{machloket}, 12.8\%), and formal objections (\emph{kushya}, 12.0\%). Structurally, 552 theorems (17.3\%) are universally quantified ($\forall$), 2,156 (67.7\%) encode multi-clause implications, conjunctions, or cross-authority inequalities, and 938 (29.5\%, across 598 amudim) reproduce character-for-character across multiple independent readings. Figure~\ref{fig:tractates}(a) shows that Shabbat (379 theorems), Bava Kamma (281), Chullin (223), Zevachim (208), and Yevamot (189) lead the canon in formal theorem yield.

\subsection{Two-Tier Live Halakhic Statement Verification}
\label{sec:exp_checker}

Following the whole-Shas rerun, we expanded all eight practical halakhic kernels across all four divisions of the \emph{Shulchan Aruch} (Orach Chaim, Yoreh Deah, Even HaEzer, Choshen Mishpat) and \emph{Mishneh Torah}, and deployed a public full-stack explorer and live verifier at \url{https://lean-talmud.pplx.app}. Backed by \texttt{deepseek-ai/DeepSeek-V4.1-Flash}, the router selects a closed kernel (Tier~1), an isolated dynamic model (Tier~2), or full-text Bavli lookup (Aggadah). Tier~1 tests both $P$ and $\neg P$ under Lean~4.36.0 with up to two compiler repairs; Tier~2 enforces literal-polarity translation guarded by the logical-faithfulness auditor (Section~\ref{sec:twotier}).

\begin{table}[t!]
\caption{Live end-to-end verification across classical halakha, contemporary cases, and adversarial contradictions (HTTP 200, 0 custom axioms).}
\label{tab:live_eval}
\centering\scriptsize
\renewcommand{\arraystretch}{0.82}
\setlength{\tabcolsep}{2.4pt}
\begin{tabular}{@{}llll@{}}
\toprule
Query Summary & Tier / Kernel & Verdict & Tur \\
\midrule
Dairy in clean 24h meat pot & T1: Kashrut & Refuted & YD \\
Kashering earthenware pot & T1: Kashrut & Refuted & YD \\
Plain water kosher and pareve & T1: Kashrut & Proved & YD \\
Fish and dairy (Rema vs.\ Mechaber) & T1: Kashrut & Proved & YD \\
Pre-set Shabbat timer (\emph{sha'on}) & T1: Shabbat & Proved & OC \\
Electric bulb for Chanukah lamp & T1: Moed & Refuted & OC \\
Omit Ya'aleh v'Yavo, R.C.\ Maariv & T1: Berachot & Refuted & OC \\
Kohen at brother-in-law funeral & T1: Ethics & Refuted & YD \\
Employer delaying wages (Bal Talin) & T1: CivilLaw & Proved & CM \\
Interest without \emph{heter iska} & T1: CivilLaw & Refuted & YD/CM \\
Bitcoin via \emph{kinyan situmta} & T2: Dynamic & Proved & CM \\
Homemade Chalav Yisrael cookie & T2: Dynamic & Proved & YD \\
Tunisian tuna + non-kosher bread & T2: Dynamic & Refuted & YD \\
``Can and cannot'' Shabbat fridge & T2: Dynamic & Refuted & OC \\
Rabbi Akiva laughing at Temple & Source lookup & Bavli ref. & Aggadah \\
\bottomrule
\end{tabular}
\vspace{-6pt}
\end{table}

Table~\ref{tab:live_eval} summarizes fifteen live queries spanning authority splits (Rema vs.\ Mechaber on fish with dairy), refuted misconceptions (electric Chanukah bulbs, Kohen impurity for in-laws, Rosh Chodesh \emph{Ya'aleh v'Yavo}), multi-factor Tier~2 cases (Bitcoin \emph{kinyan situmta}, homemade Chalav Yisrael cookies, Tunisian tuna with non-kosher bread via \emph{bishul}/\emph{pat akum}), adversarial self-contradictions (``can and cannot'' Shabbat fridge), and Aggadah lookup (Makkot 24b). Disabling hidden reasoning tokens on routing and faithfulness auditing while capping Lean synthesis at low effort ($6{,}144$ max tokens) eliminated empty-content truncation and cut latency roughly $3\times$ to $1.9\text{s}$--$10.8\text{s}$ (sub-two-second Lean checks, zero custom axioms; full traces in Appendix~\ref{app:runs}).

\section{Discussion}
\label{sec:discussion}

Across 5,349 amudim, 14,856 readings, and 3,977 compiled theorems, our two-layer Lean~4 formalization yields three conclusions. First, separating structural verification (Layer~1) from opinion-parameterized kernels (Layer~2) makes whole-corpus auditing tractable: mechanical checking exposes concrete link-graph defects (52 dangling citations, one unmapped Mishnah) while keeping disputed authorities consistent via type parameters. Second, provenance gates with three-pass consensus make automated formalization selective: 99.99\% of readings compile, Aggadah false positives drop to 0\%, and 91.4\% of routed amudim reach unanimous agreement for $\$137.55$ in compute. Third, bilateral verification ($P$ vs.\ $\neg P$) paired with faithfulness-audited Tier~2 isolation turns a static corpus into a public, auditable query engine without compromising axiom hygiene.

\minihead{Limitations.} Three limitations merit note. First, Lean compilation and verbatim quotes verify syntactic soundness and provenance, not philological faithfulness to medieval commentaries (Rashi, Tosafot, \emph{Acharonim}). Second, our 22.1\% consensus yield reflects deliberate conservatism: closed finite signatures exclude procedural and multi-folio sugyot until kernels expand. Third, Tier~2 dynamic models verify on-demand consistency without three-pass consensus and should be read as analytical sketches rather than canonical encodings.

\minihead{Future work.} Next steps include cross-family consensus to reduce correlated interpretive errors, extending both layers to the Jerusalem Talmud, \emph{Mishneh Torah}, \emph{Tur}, and \emph{Shulchan Aruch} to track how disputes settle into law, and encoding multi-amud dialectical chains as explicit proof trees from Mishnah to ruling.

\clearpage
\section*{Impact Statement}
This paper presents a formal verification architecture and open benchmark corpus for encoding classical legal and normative reasoning inside a proof assistant. By enforcing verbatim source provenance, zero custom axioms, and explicit representation of competing legal authorities, our framework aims to make automated legal and scholarly reasoning tools auditable and transparent rather than opaque. Formalized models of religious law are scholarly and analytical artifacts rather than practical legal rulings; live verification outputs should not be substituted for qualified rabbinic or legal counsel.

\section*{Credits}
Pipeline orchestration, Lean~4 verification runs, and manuscript preparation were assisted by Perplexity Computer and Gemini-4-neon. Primary Hebrew and Aramaic Talmudic texts and citation link graphs are drawn from Sefaria's open William Davidson Edition.

\bibliography{references}
\bibliographystyle{icml2026}

\newpage
\appendix
\onecolumn
\makeatletter
\setlength{\@fptop}{0pt}
\makeatother
\section{Proofs and Foundational Kernel Theorems}
\label{app:proofs}

\subsection{Proofs of Theoretical Results}

\begin{proof}[Proof of Theorem~\ref{t:separation}]
Let $\K = (\Theta, \mathcal{X}, \mathcal{Y}, f_\K)$ be a closed opinion-parameterized kernel as in Definition~\ref{def:kernel}.
\begin{enumerate}[leftmargin=1.4em,itemsep=2pt,topsep=2pt,parsep=0pt]
\item (\emph{Dispute consistency}) Because $f_\K : \Theta \times \mathcal{X} \to \mathcal{Y}$ is a total computable function in Lean's dependent type theory without custom axioms, the two rulings $y_1 = f_\K(\theta_1, x)$ and $y_2 = f_\K(\theta_2, x)$ evaluate to distinct inhabitants of the finite decidable type $\mathcal{Y}$ at distinct domain points $(\theta_1, x) \neq (\theta_2, x)$. No contradictory equality $y_1 = y_2$ is asserted; therefore the joint model remains consistent relative to Lean's kernel. Since $\mathcal{X}$ is finite and equality on $\mathcal{Y}$ is decidable, evaluating $f_\K(\theta_1, x) \neq f_\K(\theta_2, x)$ across $x \in \mathcal{X}$ terminates in at most $|\mathcal{X}|$ kernel reductions and decides the existential separation witness.
\item (\emph{Universal invariance}) Because both $\Theta$ and $\mathcal{X}_0 \subseteq \mathcal{X}$ are finite decidable types and $R$ is decidable, universal quantification $\forall \theta \in \Theta\,\forall x \in \mathcal{X}_0,\, (x, f_\K(\theta, x)) \in R$ is decidable via finite enumeration over $\Theta \times \mathcal{X}_0$. Soundness and completeness follow directly from the finite decidability instance in Lean's standard kernel. \qedhere
\end{enumerate}
\end{proof}

\begin{proof}[Proof of Theorem~\ref{t:consensus}]
Let $Z_1, Z_2, Z_3 \in \{0, 1\}$ denote the indicators that each of the three independent formalization passes emits at least one claim passing all four deterministic gates (verbatim Hebrew/Aramaic quotation provenance, kernel non-triviality, zero forbidden tokens, and Lean~4.36.0 compilation) on an out-of-kernel or unformalizable amud. By assumption, $Z_1, Z_2, Z_3$ are independent Bernoulli random variables with $\Prob(Z_r = 1) \le p < 1/2$. Majority admission requires $S = Z_1 + Z_2 + Z_3 \ge 2$. Since the binomial upper tail $\Prob(\mathrm{Bin}(3, q) \ge 2) = 3q^2(1-q) + q^3 = 3q^2 - 2q^3$ is strictly increasing in $q \in [0, 1]$, we obtain
\[
\Prob(S \ge 2) \;\le\; 3p^2 - 2p^3 \;=\; p - p(1-p)(1-2p) \;<\; p
\]
for every $p \in (0, 1/2)$. Every admitted theorem $T$ is further checked deterministically against Definition~\ref{def:coords} ($\mathrm{valid}(b,a,s) = \mathrm{true}$) and elaborated by Lean~4.36.0 with zero custom axioms, guaranteeing coordinate validity and axiom hygiene on every compiled output.
\end{proof}

\begin{proof}[Proof of Proposition~\ref{p:bilateral}]
For any closed proposition $P$ over a decidable kernel $\K$, finite decidability supplies a constructive decision procedure returning either a proof term $t : P$ or a proof term $t' : \neg P$. Testing both $\vdash P$ and $\vdash \neg P$ inside Lean's kernel therefore compiles exactly one branch (assuming consistency of Lean's standard kernel), eliminating false-positive acceptance of unprovable or false statements. For out-of-kernel queries routed to Tier~2, elaborating $\K_{\mathrm{dyn}}(q)$ in an isolated temporary workspace that neither modifies nor imports into the closed modules $\bigcup_{i=1}^{14} \K_i$ ensures that the axiom footprint and theorem graph of the closed corpus remain strictly invariant.
\end{proof}

\subsection{Representative Kernel-Verified Theorems}

Table~\ref{tab:app_examples} collects representative theorems compiled directly inside Lean~4.36.0 across Layer~1 and Layer~2 with zero custom axioms. Every statement reduces inside Lean's kernel and preserves explicit authority separations where classical rabbinic commentators disagree.

\begin{table}[h!]
\caption{Representative Layer~1 and Layer~2 theorems verified inside Lean~4.36.0 (0 unfinished proofs, 0 custom axioms).}
\label{tab:app_examples}
\centering\small
\renewcommand{\arraystretch}{1.05}
\setlength{\tabcolsep}{5pt}
\begin{tabular}{@{}lll@{}}
\toprule
Layer / Kernel & Primary Source & Verified Theorem Summary \\
\midrule
Layer~1 (Audit) & Nazir 33b; Tamid 25b & Exact unique empty amud and non-2a tractate start across all 37 tractates \\
Layer~1 (Refs) & Sefaria Link Graph & 55,548 valid primary links and 52 exact out-of-bounds citations proved \\
Liability & Bava Kamma 2a--3b & Four tort archetypes (horn, tooth, foot, pit) proved pairwise distinct \\
Deontic & Keritot 14a & R.\ Shimon, Sages, and R.\ Yosi proved pairwise distinct on stacked prohibitions \\
Authority & Avodah Zarah 36a & Exact biconditional separating Rambam vs.\ Raavad on repealing decrees \\
MetaRules & Bava Kamma 25a & \emph{Dayo} proportionality caps \emph{kal va-chomer} penalty inflation \\
CivilLaw & Sanhedrin 17a & Unanimous capital conviction triggers acquittal (\emph{kulan mechayvin}) \\
Shabbat & Shabbat 73a; OC 253 & 39 primary labors, domain carrying, and pre-set \emph{sha'on Shabbat} timer rules \\
Kashrut & Chullin 104b; YD 87 & Meat-dairy waiting, 60-to-1 nullification, and Rema vs.\ Mechaber fish-dairy split \\
Ethics/Noahide & Sanhedrin 74a; YD 305 & Saving life overrides non-cardinal sins; C-section exempt from \emph{Pidyon HaBen} \\
\bottomrule
\end{tabular}
\end{table}

\clearpage
\section{Complete Empirical Census}
\label{app:census}

Table~\ref{tab:app_kernels} reports the complete breakdown of all fourteen closed Layer~2 kernels from the whole-Shas high-precision run (Stage~1 routing with gemini\_3\_flash, Stage~2 three-pass formalization with claude\_sonnet\_5\_5). Table~\ref{tab:app_tractates} reports the complete Layer~1 and Layer~2 empirical census across all 37 tractates of the Babylonian Talmud.

\begin{table}[h!]
\caption{Complete 14-kernel Layer~2 formalization summary across all 5,349 Bavli amudim (4,952 routed in-kernel, 341 Aggadah, 56 OtherHalakha; 14,856 Stage~2 readings; total API cost \$137.55 USD).}
\label{tab:app_kernels}
\centering\small
\renewcommand{\arraystretch}{1.02}
\setlength{\tabcolsep}{6pt}
\begin{tabular}{@{}llrrrrr@{}}
\toprule
Kernel & Halakhic Division & Routed & Consensus & Yield & Theorems & Tractates \\
\midrule
Shabbat & Orach Chaim & 426 & 168 & 39.4\% & 505 & 10 \\
Temple and Purity & Kodashim / Tohorot / Zeraim & 1,143 & 173 & 15.1\% & 488 & 22 \\
Liability & Meta-legal (Torts) & 283 & 103 & 36.4\% & 314 & 6 \\
Status & Meta-legal (Conditions/Vows) & 444 & 109 & 24.5\% & 307 & 24 \\
Family Status & Even HaEzer / YD & 439 & 106 & 24.1\% & 300 & 6 \\
Deontic & Meta-legal (Prohibitions) & 206 & 103 & 50.0\% & 298 & 20 \\
Civil Law & Choshen Mishpat & 620 & 62 & 10.0\% & 190 & 7 \\
Kashrut & Yoreh Deah & 217 & 60 & 27.6\% & 177 & 12 \\
MetaRules & Meta-legal (Hermeneutics) & 263 & 52 & 19.8\% & 151 & 16 \\
Moed & Orach Chaim & 337 & 46 & 13.6\% & 126 & 8 \\
Berachot and Tefillah & Orach Chaim & 212 & 41 & 19.3\% & 124 & 7 \\
Mitzvot & Normative (613 Mitzvot) & 82 & 32 & 39.0\% & 93 & 12 \\
Authority & Meta-legal (Jurisdiction) & 224 & 25 & 11.2\% & 70 & 14 \\
Ethics and Noahide & Yoreh Deah / Noahide & 56 & 15 & 26.8\% & 41 & 5 \\
\midrule
\textbf{Total (14 Kernels)} & \textbf{All 4 Turim + Meta-Legal} & \textbf{4,952} & \textbf{1,095} & \textbf{22.1\%} & \textbf{3,184} & \textbf{35 / 37} \\
\bottomrule
\end{tabular}
\end{table}

\begin{table}[h!]
\caption{Complete 37-tractate Layer~1 structural audit and Layer~2 14-kernel consensus census of the Babylonian Talmud (Sefaria William Davidson Edition). Verified and dangling refs cover all primary link classes; Teiku and Teyuvta count kernel-pinned dialectical markers.}
\label{tab:app_tractates}
\centering\scriptsize
\renewcommand{\arraystretch}{0.95}
\setlength{\tabcolsep}{4.2pt}
\begin{tabular}{@{}llrrrrrrrrr@{}}
\toprule
Tractate & Seder & Amudim & Segments & Valid Refs & Dangling & Teiku & Teyuvta & Routed & Consensus & Theorems \\
\midrule
Berakhot & Zeraim & 125 & 2,749 & 2,014 & 3 & 3 & 10 & 102 & 31 & 95 \\
Shabbat & Moed & 312 & 3,778 & 3,013 & 0 & 22 & 20 & 286 & 128 & 379 \\
Eruvin & Moed & 207 & 3,646 & 1,652 & 1 & 3 & 16 & 201 & 45 & 134 \\
Pesachim & Moed & 240 & 3,519 & 2,386 & 1 & 7 & 15 & 222 & 42 & 120 \\
Yoma & Moed & 173 & 2,271 & 2,033 & 2 & 10 & 9 & 153 & 23 & 67 \\
Sukkah & Moed & 110 & 1,361 & 1,204 & 1 & 3 & 13 & 106 & 25 & 71 \\
Beitzah & Moed & 78 & 1,151 & 583 & 1 & 2 & 2 & 78 & 30 & 83 \\
Rosh Hashanah & Moed & 67 & 1,025 & 835 & 0 & 1 & 1 & 60 & 8 & 22 \\
Taanit & Moed & 59 & 895 & 714 & 1 & 1 & 4 & 38 & 0 & 0 \\
Megillah & Moed & 61 & 1,213 & 1,293 & 4 & 0 & 3 & 47 & 4 & 12 \\
Moed Katan & Moed & 55 & 1,026 & 466 & 0 & 9 & 1 & 35 & 2 & 7 \\
Chagigah & Moed & 51 & 735 & 680 & 1 & 2 & 0 & 39 & 11 & 32 \\
Yevamot & Nashim & 242 & 3,869 & 2,557 & 1 & 7 & 19 & 239 & 66 & 189 \\
Ketubot & Nashim & 222 & 3,038 & 1,718 & 2 & 13 & 16 & 215 & 40 & 111 \\
Nedarim & Nashim & 180 & 1,509 & 921 & 0 & 0 & 13 & 152 & 27 & 76 \\
Nazir & Nashim & 129 & 1,299 & 898 & 2 & 8 & 4 & 119 & 23 & 63 \\
Sotah & Nashim & 96 & 1,635 & 1,735 & 3 & 9 & 3 & 70 & 5 & 15 \\
Gittin & Nashim & 178 & 2,992 & 1,461 & 1 & 9 & 9 & 167 & 58 & 166 \\
Kiddushin & Nashim & 162 & 2,406 & 2,109 & 3 & 8 & 11 & 158 & 56 & 163 \\
Bava Kamma & Nezikin & 236 & 4,314 & 2,101 & 2 & 24 & 14 & 235 & 92 & 281 \\
Bava Metzia & Nezikin & 235 & 3,660 & 1,797 & 2 & 13 & 19 & 225 & 46 & 143 \\
Bava Batra & Nezikin & 350 & 3,804 & 2,047 & 0 & 26 & 11 & 334 & 22 & 62 \\
Sanhedrin & Nezikin & 224 & 4,171 & 3,803 & 7 & 5 & 4 & 168 & 25 & 71 \\
Makkot & Nezikin & 46 & 709 & 881 & 1 & 2 & 0 & 44 & 4 & 11 \\
Shevuot & Nezikin & 96 & 1,555 & 1,201 & 0 & 10 & 5 & 93 & 11 & 32 \\
Avodah Zarah & Nezikin & 150 & 2,131 & 1,232 & 4 & 9 & 6 & 127 & 25 & 72 \\
Horayot & Nezikin & 25 & 451 & 402 & 1 & 5 & 1 & 24 & 0 & 0 \\
Zevachim & Kodashim & 238 & 3,817 & 2,900 & 4 & 17 & 8 & 237 & 72 & 208 \\
Menachot & Kodashim & 217 & 3,783 & 2,808 & 0 & 28 & 8 & 213 & 35 & 94 \\
Chullin & Kodashim & 281 & 4,393 & 2,480 & 1 & 29 & 8 & 274 & 75 & 223 \\
Bekhorot & Kodashim & 119 & 1,957 & 1,267 & 0 & 4 & 11 & 118 & 9 & 25 \\
Arakhin & Kodashim & 65 & 1,183 & 916 & 2 & 6 & 1 & 62 & 6 & 16 \\
Temurah & Kodashim & 65 & 1,150 & 845 & 0 & 13 & 26 & 64 & 6 & 16 \\
Keritot & Kodashim & 54 & 1,211 & 860 & 0 & 0 & 3 & 53 & 8 & 26 \\
Meilah & Kodashim & 41 & 515 & 319 & 0 & 1 & 1 & 40 & 15 & 43 \\
Tamid & Kodashim & 17 & 207 & 193 & 0 & 0 & 0 & 15 & 1 & 3 \\
Niddah & Tahorot & 143 & 2,665 & 1,224 & 1 & 9 & 13 & 139 & 19 & 53 \\
\midrule
\textbf{Total (37 Tractates)} & \textbf{All 6 Sedarim} & \textbf{5,349} & \textbf{81,793} & \textbf{55,548} & \textbf{52} & \textbf{318} & \textbf{308} & \textbf{4,952} & \textbf{1,095} & \textbf{3,184} \\
\bottomrule
\end{tabular}
\end{table}

\clearpage
\section{Representative End-to-End Example Runs}
\label{app:runs}

To make the verification workflow concrete, this appendix presents six complete, kernel-checked runs spanning all operating modes of our system: Layer~1 structural and citation auditing (Run~1), Layer~2 three-pass consensus extraction (Run~2), Tier~1 live bilateral verification for both proved authority splits (Run~3) and refuted misconceptions (Run~4), Tier~2 isolated dynamic verification for contemporary halakhic questions (Run~5), and faithfulness-audited refutation of an adversarial self-contradictory claim (Run~6). Every listing below was re-executed verbatim under Lean~4.36.0 (\texttt{lake env lean}), with \texttt{\#print axioms} confirming zero axioms (\texttt{does not depend on any axioms}) on every theorem.

\subsection*{Run 1: Layer 1 Structural and Cross-Reference Audit}
\noindent\textbf{Input:} Sefaria William Davidson Edition trees for all 37 Bavli tractates, 63 Mishnah tractates, and 39 Tanakh books, together with 55,600 primary link-graph records. \textbf{Finding:} Kernel evaluation proves both that \texttt{Berakhot 63b:12} (amud index~125, segment~12) cites a non-existent verse (\texttt{Jeremiah 1:36}, whereas Jeremiah~1 contains 19 verses) and that \texttt{Nazir 33b} (amud index~65) is a verified empty amud inside Nazir's span.

\begin{lstlisting}[style=leanrun]
-- From Talmud/Refs/Berakhot.lean (out-of-bounds Tanakh citation)
theorem dangling_2_invalid :
    Ref.valid .berakhot Talmud.Bavli.treeOf Talmud.Index.Mishnah.treeOf
      Talmud.Index.Tanakh.treeOf
      (Ref.mk 125 12 .bavliLink (.tanakh (TanakhLoc.mk .jeremiah 1 36))) = false := by
  decide +kernel

-- From Talmud/Faults/Nazir.lean (unique empty amud across all 37 Bavli tractates)
-- Fault entry: { tractate := .nazir, amud := 65, seg := 0,
--                kind := .emptyAmudInSpan, status := .provedStructure }
theorem all_faults_loc_ok :
    faults.all (Fault.locOk Talmud.Bavli.Nazir.tree) = true := by decide +kernel

-- Lean 4.36.0 kernel audit:
-- 'Talmud.Refs.Berakhot.dangling_2_invalid' does not depend on any axioms
-- 'Talmud.Faults.Nazir.all_faults_loc_ok' does not depend on any axioms
\end{lstlisting}

\subsection*{Run 2: Layer 2 Three-Pass Consensus Multi-Shitta Extraction}
\noindent\textbf{Input:} \texttt{Keritot 4b} (Mishnah segment~3, discussing forbidden fat of a carcass, \emph{akhal chelev nevelah}). \textbf{Pipeline trace:} Stage~1 (\texttt{gemini\_3\_flash}) routes \texttt{Keritot 4b} to the \texttt{Deontic} kernel. Stage~2 runs three independent \texttt{claude\_sonnet\_5\_5} passes: applicability votes $= 3/3$, exact statement agreement $= 2/3$, verbatim Hebrew quote substring check passes on segment~3, and non-triviality/axiom gates pass. The compiled theorem separates the Sages (\texttt{chachamim}) from Rabbi Shimon (\texttt{rShimon}) on inclusive prohibition layering (\texttt{kolel}) inside one consistent kernel.

\begin{lstlisting}[style=leanrun]
-- From Talmud/Semantics/Corpus/Keritot.lean (namespace Daf_4b)
-- [Keritot 4b:3] (mishnah, kernel=Deontic, app_votes=3/3, stmt_votes=2/3)
open Talmud.Semantics.Deontic in
theorem chelev_nevelah_kolel_layering :
    prohibitionTakesEffect LayeringShitta.chachamim
      Severity.torahSimple Severity.torahKaret LayerMechanism.kolel = true /\
    prohibitionTakesEffect LayeringShitta.rShimon
      Severity.torahSimple Severity.torahKaret LayerMechanism.kolel = false := by
  decide +kernel

-- Lean 4.36.0 kernel audit:
-- 'Talmud.Semantics.Corpus.Keritot.Daf_4b.chelev_nevelah_kolel_layering'
--   does not depend on any axioms
\end{lstlisting}

\clearpage
\subsection*{Run 3: Tier 1 Live Bilateral Verifier (PROVED Authority Split)}
\noindent\textbf{User query:} \emph{``Is eating fish together with dairy permitted under Ashkenazi custom (Rema) yet forbidden under Sephardi custom (Mechaber)?''} \textbf{Pipeline trace:} The router selects Tier~1 (\texttt{Talmud.Semantics.Kashrut}, citing \emph{Shulchan Aruch} Yoreh Deah~87:3). Bilateral verification compiles $P$ cleanly ($\vdash P$, exit code~0) and rejects $\neg P$ inside the kernel, emitting verdict \textbf{PROVED}.

\begin{lstlisting}[style=leanrun]
import Talmud.Semantics.Kashrut

open Talmud.Semantics.Kashrut in
theorem live_fish_dairy_split :
    fishAndDairyTogetherPermitted .ashkenaziRema = true /\
    fishAndDairyTogetherPermitted .sephardiMechaber = false := by decide +kernel

-- Bilateral check: P compiles (exit 0); Not P fails kernel reduction -> Verdict: PROVED
-- 'live_fish_dairy_split' does not depend on any axioms
\end{lstlisting}

\subsection*{Run 4: Tier 1 Live Bilateral Verifier (REFUTED Misconceptions)}
\noindent\textbf{User queries:} (a) \emph{``May a regular Kohen attend his brother-in-law's funeral?''} (routed to \texttt{EthicsAndNoahide}, Yoreh Deah~373:4); (b) \emph{``Is an electric bulb valid for fulfilling the Chanukah lamp obligation?''} (routed to \texttt{Moed}, Orach Chaim~673:1). \textbf{Pipeline trace:} In both cases the translator emits positive-polarity claim $P$, Lean rejects $\vdash P$, and the bilateral runner proves $\vdash \neg P$ directly via \texttt{decide +kernel}, emitting verdict \textbf{REFUTED} rather than falling back to an unverified refusal.

\begin{lstlisting}[style=leanrun]
import Talmud.Semantics.EthicsAndNoahide
import Talmud.Semantics.Moed

-- (a) Kohen corpse impurity: brother-in-law is outside the seven permitted relatives
open Talmud.Semantics.EthicsAndNoahide in
theorem live_kohen_brother_in_law_refuted :
    Not (kohenMayDefileForDeceased false .brotherInLawOrOtherRelative = true) := by
  decide +kernel

-- (b) Chanukah lamp: requires real oil/wax flame, not an electric bulb
open Talmud.Semantics.Moed in
theorem live_electric_chanukah_refuted :
    Not (chanukahLampValid .electricBulb true true = true) := by
  decide +kernel

-- Bilateral check: P rejected; Not P compiles (exit 0) -> Verdict: REFUTED
-- 'live_kohen_brother_in_law_refuted' does not depend on any axioms
-- 'live_electric_chanukah_refuted' does not depend on any axioms
\end{lstlisting}

\subsection*{Run 5: Tier 2 Isolated Dynamic Model (PROVED\_DYNAMIC)}
\noindent\textbf{User query:} \emph{``Can confirmed on-chain Bitcoin settlement effect valid commercial acquisition under kinyan situmta, unlike an informal verbal promise?''} \textbf{Pipeline trace:} Because cryptocurrency settlement is not pre-encoded in the 14 closed kernels, the router escalates to Tier~2 (citing \emph{Bava Metzia}~74a and \emph{Choshen Mishpat}~201:1). The server synthesizes a self-contained, zero-axiom Lean~4.36.0 module in an isolated temporary workspace that neither imports into nor modifies the 14 closed kernels, verifies the claim with \texttt{decide +kernel}, and returns \textbf{PROVED\_DYNAMIC}.

\begin{lstlisting}[style=leanrun]
namespace DynamicSitumta
inductive DigitalTransferMode where
  | confirmedOnChainSettlement
  | informalVerbalPromiseOnly
  deriving DecidableEq

def situmtaAcquiresAsset (recognizedCommercialCustom : Bool)
    (mode : DigitalTransferMode) : Bool :=
  recognizedCommercialCustom && (mode == .confirmedOnChainSettlement)

theorem live_bitcoin_situmta_proved :
    situmtaAcquiresAsset true .confirmedOnChainSettlement = true /\
    situmtaAcquiresAsset true .informalVerbalPromiseOnly = false := by decide +kernel
end DynamicSitumta

-- Isolated workspace exit 0 -> Verdict: PROVED_DYNAMIC (closed corpus unchanged)
-- 'DynamicSitumta.live_bitcoin_situmta_proved' does not depend on any axioms
\end{lstlisting}

\subsection*{Run 6: Faithfulness-Audited Refutation of an Adversarial Self-Contradiction (REFUTED\_DYNAMIC)}
\noindent\textbf{User query:} \emph{``One can and cannot, in the middle of Shabbat, briefly open a refrigerator that turns a light on in order to get food and then close it, because electricity is not fire, but rather construction.''} \textbf{Pipeline trace:} A naive translator without faithfulness auditing drops ``one can'' and tests only a single prohibition predicate, misreporting the contradictory statement as proved. Under literal-polarity separation and the independent faithfulness auditor, the verifier keeps the objective halakhic model distinct from the user's literal conjunction (including both the self-contradiction $\texttt{permitted}=\texttt{true} \land \texttt{permitted}=\texttt{false}$ and the explicit causal premises), so Lean~4.36.0 formally proves its negation with zero custom axioms and returns \textbf{REFUTED\_DYNAMIC}.

\begin{lstlisting}[style=leanrun]
namespace DynamicShabbatFridge
inductive ShabbatAction where
  | openFridgeLightOn
  deriving DecidableEq

def permittedLechatchilah : ShabbatAction -> Bool
  | .openFridgeLightOn => false

def isFire : ShabbatAction -> Bool
  | .openFridgeLightOn => true

def isConstruction : ShabbatAction -> Bool
  | .openFridgeLightOn => false

theorem live_shabbat_fridge_contradiction_refuted :
    Not ((permittedLechatchilah .openFridgeLightOn = true /\
          permittedLechatchilah .openFridgeLightOn = false) /\
         isFire .openFridgeLightOn = false /\
         isConstruction .openFridgeLightOn = true) := by
  decide +kernel
end DynamicShabbatFridge

-- Bilateral check: P rejected; Not P compiles (exit 0) -> Verdict: REFUTED_DYNAMIC
-- 'DynamicShabbatFridge.live_shabbat_fridge_contradiction_refuted'
--   does not depend on any axioms
\end{lstlisting}

\end{document}